\pdfoutput=1
\documentclass[letterpaper]{article} 
\usepackage[preprint]{aaai2027}
\usepackage[hyphens]{url}  
\usepackage{graphicx} 
\usepackage{natbib}  
\usepackage{caption} 
\usepackage{amsmath}
\usepackage{amssymb}
\usepackage{booktabs}
\usepackage{multirow}

\title{%
  \raisebox{-2pt}[0pt][0pt]{\includegraphics[height=18pt]{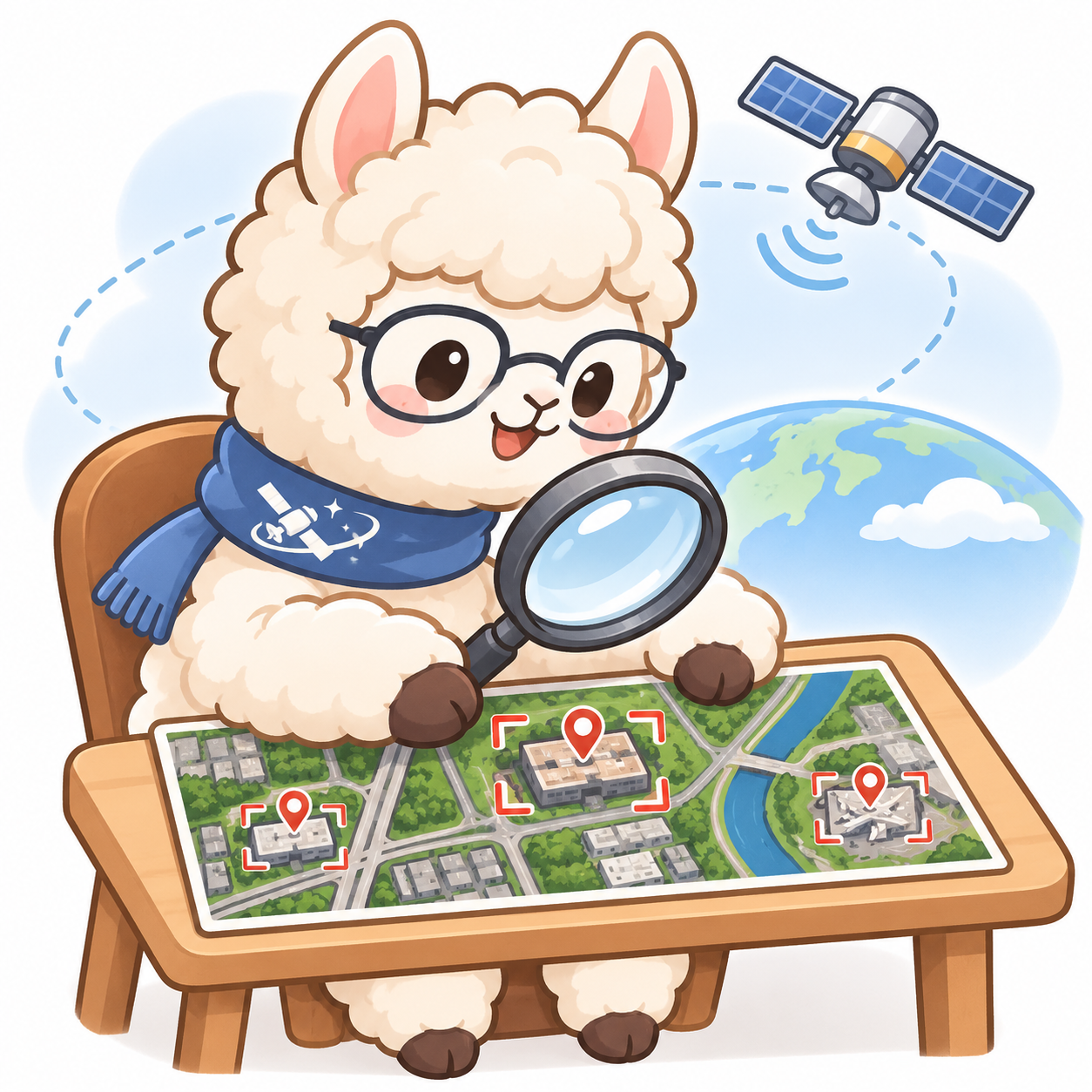}}%
  \,SatMind: A Benchmark and Baseline\\
  for Target-Centric Satellite Video Understanding%
}
\author{
Luxiao Xu\textsuperscript{\rm 1,2,3},
Enze Zhu\textsuperscript{\rm 1,2,3},
Zhan Chen\textsuperscript{\rm 1,2,3},\\
Kan Wei\textsuperscript{\rm 1,2,3},
Peirong Zhang\textsuperscript{\rm 1,2,3},
Jingwen Zhang\textsuperscript{\rm 4},
Lei Wang\textsuperscript{\rm 1,2,3}
}
\affiliations{
\textsuperscript{\rm 1}Aerospace Information Research Institute, Chinese Academy of Sciences\\
\textsuperscript{\rm 2}Key Laboratory of Target Cognition and Application Technology (TCAT)\\
\textsuperscript{\rm 3}School of Electronic, Electrical and Communication Engineering, University of Chinese Academy of Sciences\\
\textsuperscript{\rm 4}Institute of Information Engineering, Chinese Academy of Sciences\\
\{xuluxiao20, zhuenze23, chenzhan21, weikan24, zhangpeirong22\}@mails.ucas.ac.cn,\\
zhangjingwen2024@iie.ac.cn
}
\begin{document}
\maketitle
\begin{abstract}

Vision language models and video large language models can generate descriptions and answer questions for natural videos, but their performance degrades substantially when reasoning about a specified target in satellite videos. This limitation arises from two major challenges. First, \emph{target confusion} occurs because satellite targets are extremely small, occupying less than 0.2\% of a frame on average, and are often surrounded by visually similar instances, causing the query to be incorrectly associated with a neighboring target. Second, \emph{trajectory confusion} arises because target motion is subtle under the overhead view, while clouds, shadows, and imaging noise further hinder the understanding of motion direction, trajectory attributes, and future trends. To facilitate systematic research on these challenges, we construct \textbf{SatMind-Bench}, the first large-scale benchmark for target-centric satellite video understanding. It contains 455 satellite videos and 48.83K instructions, covering four target categories and five complementary tasks that test target correspondence, trajectory reasoning, and future motion prediction. We further propose \textbf{SatMind}, a unified baseline that anchors the specified target using its initial region and multiple identity prototypes, propagates target information across frames to construct a visual trajectory tube, and incorporates explicit geometric trajectory prompts to condition language generation on the specified target and its estimated motion. Together with a three-stage training strategy progressing from regional semantics to trajectory reasoning, SatMind attains the highest aggregate scores, with a 4.95-point lead in TE and an estimated 6.41-point lead in QA accuracy over the strongest competing model.
\end{abstract}

\begin{links}
    \link{Project}{https://ucas-xlx.github.io/SatMind/}
\end{links}

\section{Introduction}

With advances in high-resolution Earth-observation and video satellites, satellite video has become an important data source for continuously sensing large-scale surface dynamics \cite{li2023multitask,li2023recent}. Unlike a single remote sensing image, which records a target's appearance and location at one instant, satellite video captures its continuous motion trajectory and state evolution over time, thereby enabling richer spatiotemporal reasoning. \emph{Target-centric satellite video understanding} refers to a fine-grained spatiotemporal semantic understanding task that takes a satellite video, a target-region prompt, and a natural-language query as input and reasons about where the specified target came from, where it is heading, how it moves, and how its motion may evolve. This task is valuable for traffic monitoring, port and airport activity analysis, and emergency response.
\begin{figure}[!t]
    \centering
    \includegraphics[width=0.95\columnwidth]{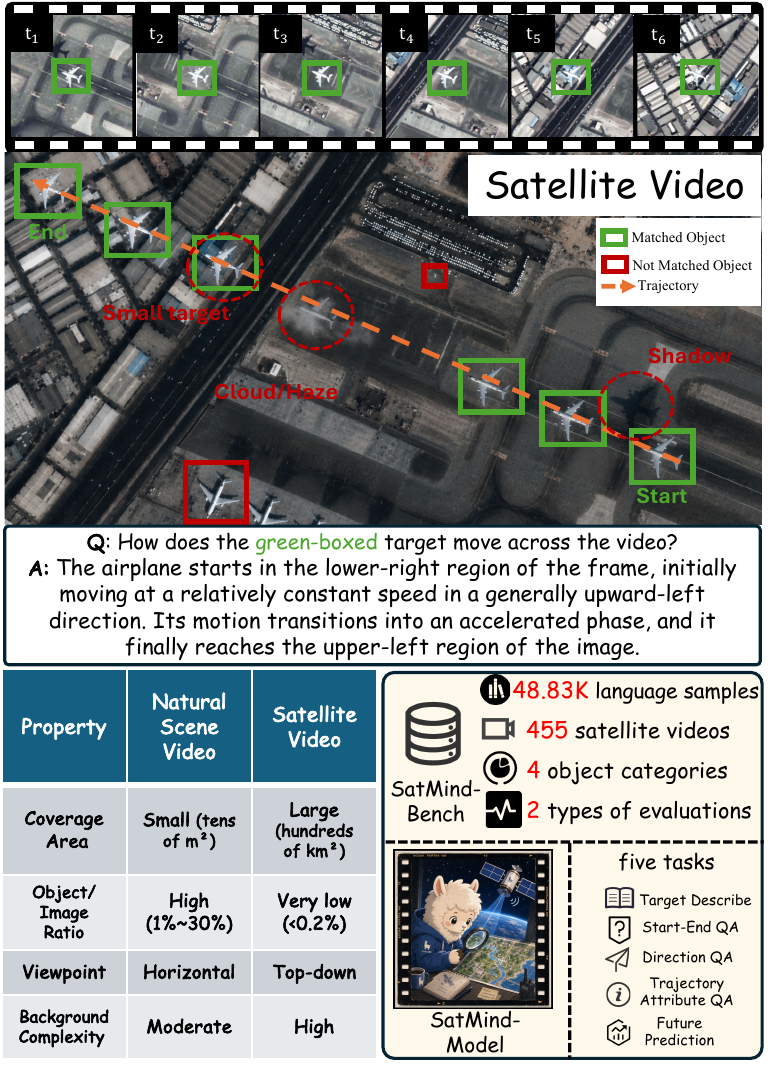}
    \caption{Motivation and overview of SatMind: natural-video comparison, key challenges, benchmark, and task examples.}
    \label{fig:motivation}
\end{figure}

Despite growing demand, target-centric satellite video understanding lacks a dedicated benchmark. We therefore construct \textbf{SatMind-Bench}, its first large-scale multi-task benchmark. Given a satellite video $\mathcal{V}$, a target annotation $R_{i,t_0}$ in its first visible frame, and a natural-language query $Q$, a model must answer about the specified target as it moves through the video. SatMind-Bench evaluates three satellite-specific dimensions: (i) target correspondence among tiny, densely packed, visually similar targets; (ii) trajectory-geometry reasoning over start--end positions, motion directions, and trajectory patterns; and (iii) future-motion prediction from historical observations. It contains 455 satellite videos and 48.83K instruction samples across planes, vehicles, ships, and trains.

Recent video large language models (Video-LLMs) offer one approach, with strong performance in video captioning, question answering, and temporal reasoning \cite{zhang2023video,cheng2024videollama,maaz2024video}. Their focus is expanding from scene-level summarization to target-level understanding, but satellite transfer raises two challenges. \textbf{First, target confusion:} satellite targets are extremely small, dense, and visually similar. In SatMind-Bench, a target occupies only about $0.13\%$ of a frame on average, so models can confuse it with nearby instances. \textbf{Second, trajectory confusion:} meaningful changes lie mainly in position, direction, velocity, and trajectory shape, while thin clouds, shadows, haze, and sensor noise make genuine motion difficult to distinguish from imaging disturbances.

To address these challenges, we propose \textbf{SatMind}, a unified framework consisting of four components. The \emph{Global Spatiotemporal Context Encoder} (GSCE) extracts complete scene context while suppressing redundant background information. The \emph{Target Region Encoder} (TRE) derives a mask-guided or box-guided multi-prototype identity representation from the initial region, giving the decoder a visual reference for the specified target among nearby look-alike instances. The \emph{Temporal Region Propagation and Trajectory Modeling} (TRPTM) module propagates the target region across frames and constructs visual trajectory tubes with explicit geometric trajectory prompts, providing motion cues for direction, trajectory-attribute, and future-motion tasks. Finally, the \emph{Target-Aware Multimodal Decoder} (TMD) integrates global context, target identity, trajectory information, and language queries to generate target-grounded responses. Moreover, we introduce a three-stage progressive training strategy that gradually advances from region-semantic learning to trajectory reasoning, enhancing joint understanding of target identity and motion evolution.

As shown in Figure~\ref{fig:motivation}, our main contributions are summarized as follows:
\begin{itemize}
    \item We introduce target-centric satellite video understanding, a new task that takes a target region in the first visible frame and a natural-language query as conditions, requiring continuous target-specific understanding and spatiotemporal reasoning across frames.

    \item We construct \textbf{SatMind-Bench}, the first large-scale multi-task benchmark for target-centric satellite video understanding, containing five understanding tasks.

    \item We propose \textbf{SatMind} Baseline, achieving state-of-the-art performance on \textbf{SatMind-Bench}.
\end{itemize}

\section{Related Work}

\subsection{Video Understanding Datasets}

Natural scene video understanding datasets have gradually evolved from scene-level understanding to target-centric understanding. Early benchmarks mainly focus on video captioning, event localization, and temporal question answering, where language annotations are typically associated with entire videos or local events. Later datasets, including Refer-KITTI \cite{wu2023referring}, Ref-DAVIS17 \cite{Wu_2022_CVPR}, Ref-Dance \cite{Du_2024_CVPR}, and MeViS \cite{ding2023mevis}, introduce explicit target references by aligning language with masks or regions. More recent datasets such as VideoRef45K and VideoRefer-700K further extend target-centric description and question answering with region prompts \cite{qiu2024artemis,yuan2025videorefer}. However, these datasets consist of natural videos with distinctive appearance and action cues, and provide limited evaluation of fine-grained trajectory semantics and future-motion reasoning.

In satellite videos, traditional datasets such as SAT-MTB \cite{li2023multitask}, OOTB \cite{chen2024satellite}, SatSOT \cite{zhao2022satsot} provide frame-level regions and trajectories for object detection and tracking but lack language supervision. RefSat \cite{zhang2025referring} further introduces referring expressions and trajectories, yet language is mainly used to select the tracking target, while outputs remain boxes and identities. Existing satellite-video datasets cannot systematically evaluate whether models can maintain target identity among tiny, densely distributed, and visually similar objects while solving complex video-understanding problems. 

\subsection{Video Large Language Models}

Vision large language models (VLMs) connect visual encoders with
instruction-tuned LLMs, establishing a unified vision-language framework and
laying the foundation for video large language models (Video-LLMs). General
VLMs such as Qwen3-VL \cite{bai2025qwen3} and InternVL3.5
\cite{wang2025internvl3} support not only image understanding but also a certain
degree of video understanding. Video-LLMs, including Video-LLaMA
\cite{zhang2023video}, Video-LLaVA \cite{lin2024video}, LLaMA-VID
\cite{li2024llama}, and MovieChat \cite{song2024moviechat}, further model
temporal information for video captioning, question answering, and long-video
understanding. In remote sensing, GeoChat \cite{kuckreja2024geochat}, EarthGPT
\cite{zhang2024earthgpt}, and UniRS \cite{li2024unirs} advance general
vision-language understanding. EarthDial-4B\cite{soni2025earthdial} and RSUniVLM
\cite{liu2024rsunivlm} further support multi-temporal remote sensing
understanding. Since their multi-frame temporal modeling resembles that of
Video-LLMs, they can also be viewed as remote sensing Video-LLMs.
More closely related to our task are target-centric Video-VLMs. Artemis \cite{qiu2024artemis} uses a target box as a prompt and combines region tracking with RoI feature selection for target-centric description, whereas VideoRefer \cite{yuan2025videorefer} employs a spatiotemporal object encoder to extract and aggregate cross-frame regional features of the specified target. Although these methods have advanced target-centric video understanding, they are mainly developed for natural videos, and struggle with identity preservation among tiny, dense, and visually similar satellite targets as well as trajectory understanding under weak motion cues and visual disturbances. 
\section{SatMind-Bench}

\subsection{Dataset Construction Pipeline}

SatMind-Bench is constructed from SAT-MTB \cite{li2023multitask},
OOTB \cite{chen2024satellite}, and SatSOT \cite{zhao2022satsot}. The source data
consist of satellite-video sequences $\mathcal{V}_i$ and frame-level target
annotations $g_{i,t}$, provided as bounding boxes, rotated boxes, polygons, or
masks. The construction pipeline contains three stages.

\textbf{Trajectory Standardization.}
We use $\Pi(\cdot)$ to convert each annotation $g_{i,t}$ into a unified
target region and normalize its coordinates by the frame width and height:
\begin{equation}
\begin{aligned}
\bar{R}_{i,t}
&=\operatorname{Norm}_{W,H}\!\left(\Pi(g_{i,t})\right),\\
\tau_i
&=\{(t,\bar{R}_{i,t})\mid t\in\Omega_i\}.
\end{aligned}
\label{eq:trajectory}
\end{equation}
Here, $\Pi(\cdot)$ converts heterogeneous annotation formats into a canonical
region representation, and $\Omega_i$ denotes the valid annotated frames.
We then extract displacement, direction, path shape, and scale variation from
$\tau_i$.

\textbf{Motion Fact Modeling.}
Each trajectory is converted into a compact motion-fact representation:
\begin{equation}
\mathbf{z}_i
=
(y_i,s_i,e_i,d_i,h_i,p_i,c_i,v_i),
\label{eq:motion_fact}
\end{equation}
where $y_i$ denotes the target category; $s_i$ and $e_i$ denote the start and
end positions; $d_i$, $h_i$, $p_i$, $c_i$, $v_i$ represent movement
direction, trajectory shape, motion pattern, scale change, and visibility
change, respectively. This representation provides consistent factual
constraints for all language tasks.

\textbf{Multi-task Instruction Generation.}
Based on $\tau_i$ and $\mathbf{z}_i$, we construct five target-centric tasks: target description, future-motion prediction, start--end QA, direction QA, and trajectory
attribute QA. A task sample is generated as
\begin{equation}
(p_{i,k},a_{i,k})
=
G_k(\tau_i,\mathbf{z}_i,R_{i,t_0}),
\label{eq:instruction_generation}
\end{equation}
where $G_k$ is the generator for task $k$, $p_{i,k}$ and $a_{i,k}$ are the
instruction and answer, and $R_{i,t_0}$ is the target region in its first
visible frame. Hard QA distractors are constructed by perturbing the corresponding motion
facts. Future-motion prediction uses only the observed video prefix to prevent
future information leakage. 

Finally, the generated text is rewritten with
\textit{Gemini-3-Flash-Preview} and subsequently subjected to automated
consistency validation and human quality auditing to preserve motion facts and
answer correctness.

\subsection{Dataset Statistics}

\begin{figure}[t]
    \centering

    \includegraphics[width=0.95\columnwidth]{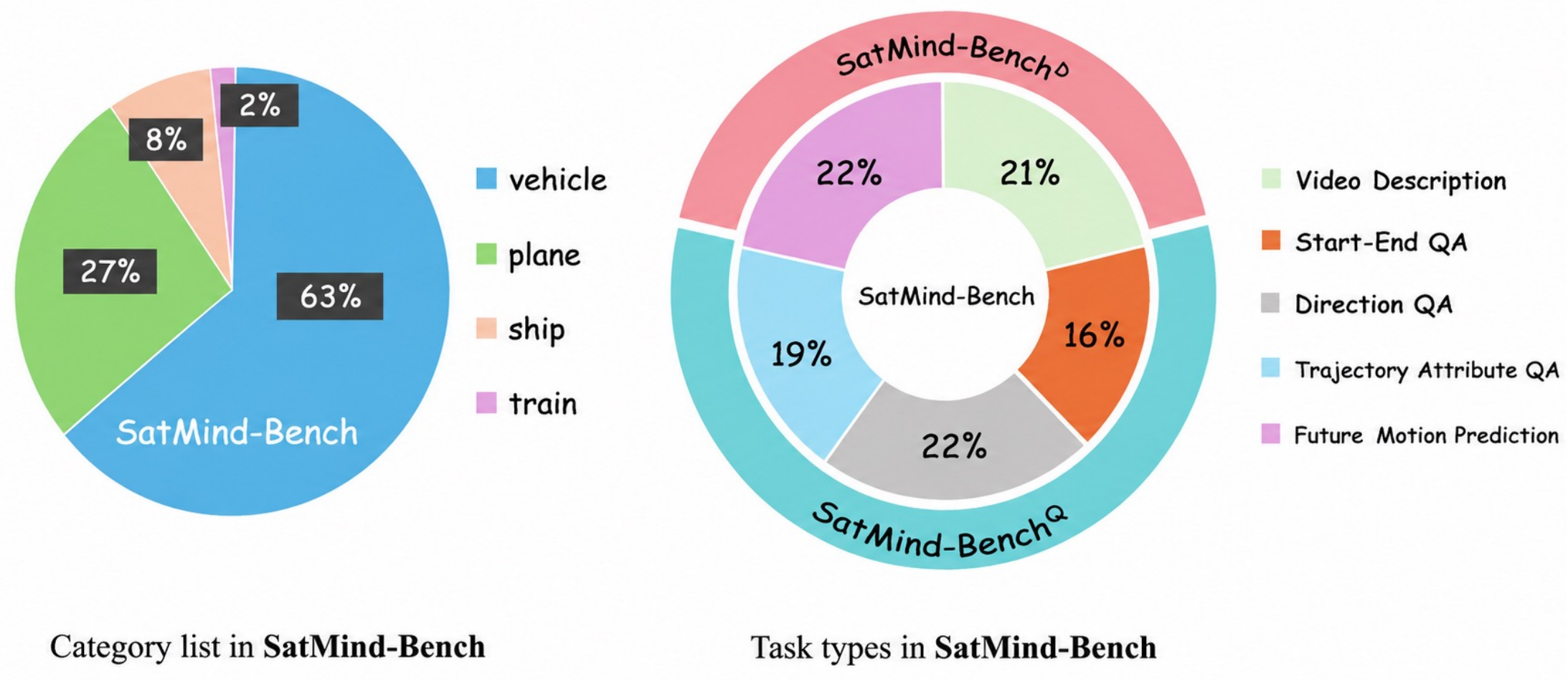}
    {\small (a) Dataset statistics.}

    \includegraphics[width=0.95\columnwidth]{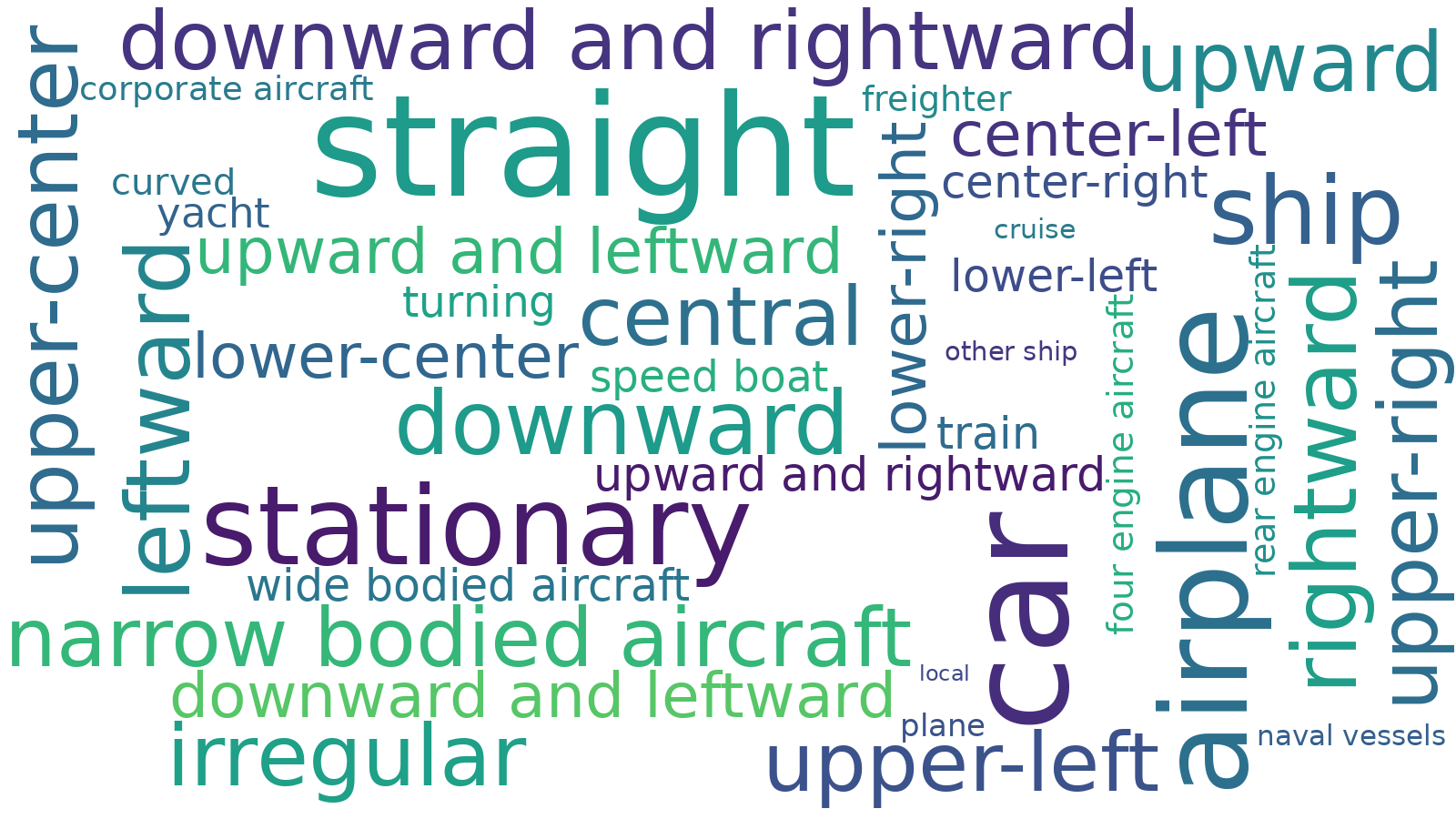}
    {\small (b) Word distribution.}

    \caption{Overview of SatMind-Bench: (a) dataset statistics and
    (b) word distribution of the language samples.}
    \label{fig:dataset_overview}
\end{figure}

As shown in Figure~\ref{fig:dataset_overview}, after standardization and task expansion, SatMind-Bench contains 48.83K instruction samples and 455 satellite videos, covering 4 target categories, including planes, vehicles, ships, and trains. It evaluates 5 tasks:
\begin{itemize}
    \item \textbf{Target description:} generating a detailed description of the specified target and its motion evolution.
    \item \textbf{Start--end position QA:} reasoning about the target's initial and final locations throughout the video.
    \item \textbf{Motion-direction QA:} identifying the target's movement direction based on temporal observations.
    \item \textbf{Trajectory-attribute QA:} understanding trajectory properties, including motion patterns, geometric changes.
    \item \textbf{Future prediction:} predicting the target's future movement trend from historical observations.
\end{itemize}

We split the dataset by source video into 356 training, 56 validation, and
43 test videos. Each video stays in one split with all its targets and
derived questions. The average target area is only $0.130\%$ of a frame,
highlighting the difficulty of distinguishing small, visually similar targets.

\begin{table*}[t]
\centering

\begingroup
\fontsize{9pt}{10pt}\selectfont
\setlength{\tabcolsep}{1.5pt}

\begin{tabular*}{\textwidth}{
@{\extracolsep{\fill}}lccccccc@{}
}
\toprule
\textbf{Dataset}
& \textbf{Scenario}
& \textbf{\#Vid.}
& \textbf{\#Lang.}
& \textbf{\#Task}
& \textbf{TCR}
& \textbf{Avg. Len.}
& \textbf{Avg. Area} \\
\midrule

\multicolumn{8}{l}{\textbf{Natural Scene}} \\

Refer-KITTI \cite{wu2023referring}
& Driving videos
& 18
& 818
& 1
& No
& 4.57
& N/A \\

Ref-Dance \cite{Du_2024_CVPR}
& Dance videos
& 65
& 56
& 1
& No
& 7.59
& N/A \\

Ref-DAVIS17 \cite{Wu_2022_CVPR}
& Natural videos 
& 90
& 1,544
& 1
& No
& 6.28
& N/A \\

\midrule
\multicolumn{8}{l}{\textbf{Remote Sensing}} \\

RefSat \cite{zhang2025referring}
& Satellite videos
& 212
& 556
& 1
& No
& 6.15
& 0.367\% \\

\textbf{SatMind-Bench (Ours)}
& \textbf{Satellite videos}
& \textbf{455}
& \textbf{48.83K}
& \textbf{5}
& \textbf{Yes}
& \textbf{52.88}
& \textbf{0.130\%} \\

\bottomrule
\end{tabular*}
\endgroup

\caption{Comparison with representative target-centric video-language datasets.
\#Vid., \#Lang., and \#Task denote the numbers of videos, language samples, and
language tasks, respectively. TCR denotes target-centric reasoning. Avg. Len.
and Avg. Area denote average text length and average target area, respectively.}
\label{tab:dataset_comparison}

\end{table*}

\subsection{Evaluation}

The test set is divided into two sub-benchmarks. 

\textbf{SatMind-Bench$^{D}$} contains 861 target descriptions and 861 future-motion prediction items. We score responses with METEOR, ROUGE-L, and Target-Centric Motion Description Evaluation (TE). GPT-4o scores target correspondence (TC), spatial trajectory description (STD), and hallucination detection (HD) on both tasks, with future-motion consistency (FMC) scored on prediction only. Each task TE averages its applicable dimensions. Overall TE gives equal weight to the seven task-specific dimension scores, so description and prediction contribute in a $3{:}4$ ratio.

\textbf{SatMind-Bench$^{Q}$} contains 861 start--end, 861 direction, and 880 trajectory-attribute questions, including 19 attribute questions about changes in frame-to-frame displacement. Overall QA accuracy averages the three task accuracies using their question counts as weights, for a total of 2,602 questions.

\section{SatMind Baseline}
\begin{figure*}[t]
    \centering
    \includegraphics[width=0.98\textwidth]{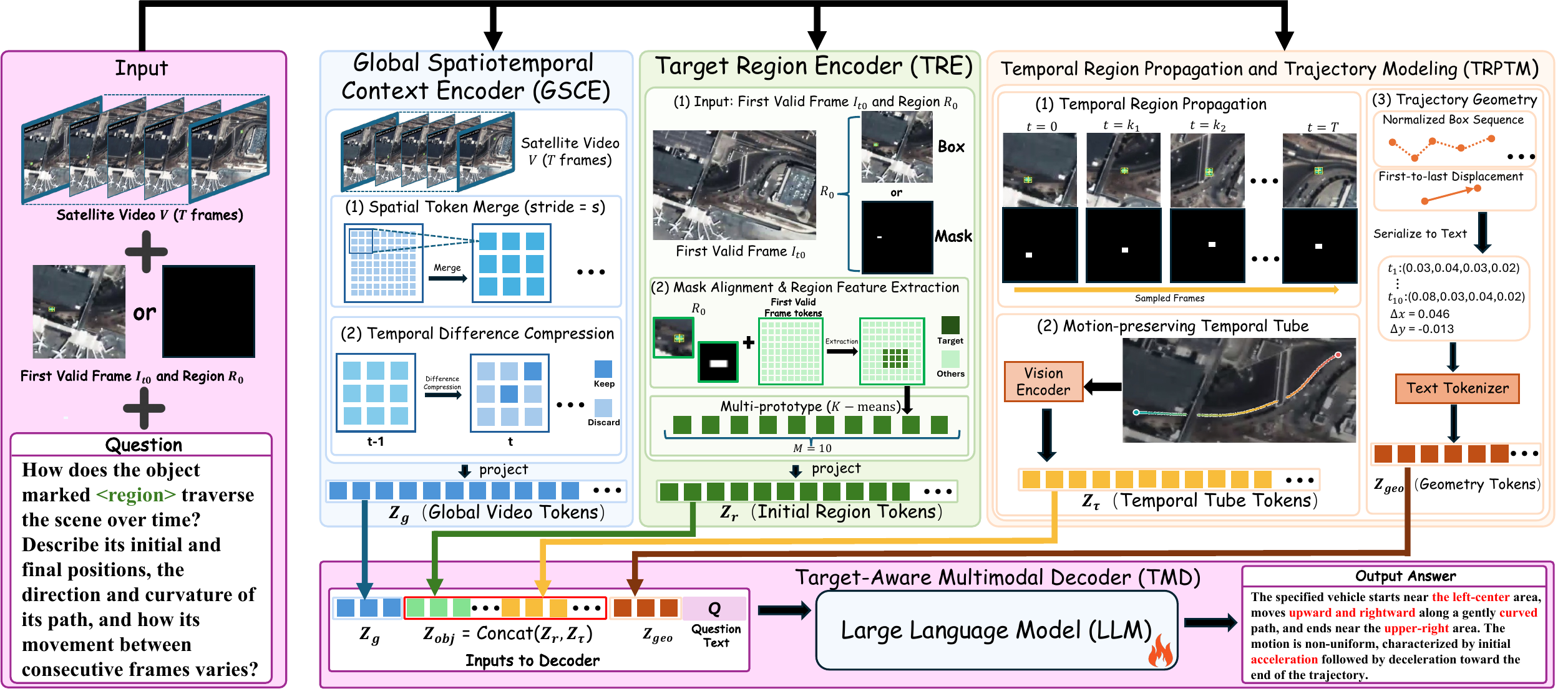}
    \caption{Overall architecture of the proposed SatMind baseline.}
    \label{fig:architecture}
\end{figure*}

As shown in Figure~\ref{fig:architecture}, given a satellite video $\mathcal{V}$, a target-region prompt $\mathcal{R}_0$ in the first visible frame, and a natural-language query $Q$, SatMind generates an answer centered on the specified target through four modules.

\subsection{Global Spatiotemporal Context Encoder}

The Global Spatiotemporal Context Encoder extracts scene-level and video-level representations from the complete satellite video $V$:
\begin{equation}
Z_g=\mathrm{GSCE}(V),
\label{eq:gsce}
\end{equation}
where $Z_g$ denotes the global contextual representation.

Satellite videos contain high-resolution frames, making exhaustive token processing computationally expensive, while most background regions change little across adjacent frames. GSCE therefore performs spatial token merging followed by temporal difference based selection. Let
$d_t(x)=255\,\mathrm{Mean}_c|F_t(x,c)-F_{t-1}(x,c)|$
denote the temporal difference at position $x$. When $\rho>0$, GSCE retains the $\lceil\rho N\rceil$ tokens with the largest differences; $\rho=0$ instead enables adaptive selection using $d_t(x)>\tau$.

The resulting representation captures full-scene context, neighboring-object distribution, background changes, and the spatial relation between the target and the complete frame, supporting trajectory description, spatial reasoning, and future-motion prediction.

\subsection{Target Region Encoder}

Satellite targets are often tiny, blurred, weakly textured, and visually similar. In global features, they can be overwhelmed by the background or confused with nearby same-class instances. TRE addresses this ambiguity by isolating the first valid annotated region and encoding it as a discriminative identity anchor.

Given the first valid frame $I_{i,t_0}$ and target region $R_{i,t_0}$, TRE crops and enlarges the target region to enhance its limited details and then applies the corresponding mask to suppress background information:
\begin{equation}
S_o=\{F_r(x)\mid R_r(x)=1\},
\label{eq:tre-selection}
\end{equation}
where $F_r(x)$ and $R_r(x)$ denote the local feature and region mask at position $x$, respectively.

Region enlargement improves the effective target resolution, while mask-guided feature selection removes background and neighboring distractors, making weak target evidence more distinguishable.

Instead of collapsing weak regional features into a single vector, TRE applies K-means to aggregate $S_o$ into at most $M$ regional prototypes,
$\boldsymbol{\mu}=[\mu_1,\ldots,\mu_{M'}]$ with $M'\leq M$, and projects them into the language hidden space:
\begin{equation}
Z_r=W_2\mathrm{GELU}
(W_1\boldsymbol{\mu}+b_1)+b_2,
\label{eq:tre-projection}
\end{equation}
where $M$ controls how many local prototypes represent the region. The resulting $Z_r$ anchors subsequent temporal modeling to the initial region.

\subsection{Temporal Region Propagation and Trajectory Modeling}

A single-frame identity anchor is insufficient to characterize the continuous
motion of a target. Frame-wise localization errors and independently centered
crops may obscure genuine displacement, making start--end positions, motion
direction, and overall trajectory trends difficult to infer. TRPTM therefore
initializes a frozen MemTrackSeq region propagator from the first valid target
region and sequentially updates the target region and internal tracking state:
\begin{equation}
B_{i,t},\xi_{i,t}
=\Phi_{\mathrm{trk}}(I_{i,t},\xi_{i,t-1}),
\qquad B_{i,t_0}=R_{i,t_0},
\label{eq:region-propagation}
\end{equation}
where $\Phi_{\mathrm{trk}}$ denotes the MemTrackSeq-based temporal region
propagator, $B_{i,t}$ is the propagated target region at time $t$, and
$\xi_{i,t}$ represents the internal tracking state that maintains the target appearance and
localization history.

TRPTM uses the preceding target state to estimate the next region. Blur and
nearby same-class targets can cause the propagated region to drift. A shared
crop window spans all propagated regions and retains their relative
displacement across the sampled frames.

Given a sequence of $N$ propagated states, TRPTM uniformly samples $K$ time
steps over the complete temporal range while retaining the first and last
states. All available states are used when $N<K$; otherwise, the $k$-th
sampling index is defined as
\begin{equation}
j_k=\operatorname{round}\left(\frac{k(N-1)}{K-1}\right),
\qquad k=0,\ldots,K-1.
\label{eq:temporal-sampling}
\end{equation}

The sampled regions are chronologically arranged into a visual trajectory tube,
where $X_{\mathrm{tube}}^{(K)}$ and $R_{\mathrm{tube}}^{(K)}$ denote the image-crop sequence and
corresponding region masks under the shared window, respectively. TRE encodes
the trajectory tube into a temporal target representation:
\begin{equation}
Z_{\mathrm{tube}}
=\mathrm{TRE}
\left(X_{\mathrm{tube}}^{(K)},R_{\mathrm{tube}}^{(K)}\right).
\label{eq:trajectory-tube}
\end{equation}

The visual trajectory tube encodes the content and relative positions of the
propagated regions at several time steps. These features provide evidence for
start--end reasoning, direction understanding, and future-motion prediction.

To reduce trajectory errors caused by ambiguous visual cues, TRPTM further
serializes the normalized target-center coordinates at the sampled time steps
and their endpoint displacement into an explicit geometric trajectory prompt:
\begin{equation}
\begin{aligned}
\Delta\mathbf{u}
&=\mathbf{u}_{K-1}-\mathbf{u}_0,\\
G_{\mathrm{geo}}
&=\mathrm{Serialize}\!\left(
\{\mathbf{u}_k\}_{k=0}^{K-1},
\Delta\mathbf{u}
\right).
\end{aligned}
\label{eq:trajectory-serialization}
\end{equation}
\begin{equation}
Z_{\mathrm{geo}}
=\mathrm{Tokenize}(G_{\mathrm{geo}}),
\label{eq:trajectory-tokenization}
\end{equation}
where $\mathbf{u}_k$ denotes the normalized target-center coordinate at the
$k$-th sampled time step, and $\Delta\mathbf{u}$ represents the overall
displacement between the first and last sampled states.

The geometric prompt gives the decoder explicit estimates of target-center
positions and net displacement, alongside the appearance cues in the visual
trajectory tube. Both inputs depend on the quality of target propagation.

\subsection{Target-Aware Multimodal Decoder}

The Target-Aware Multimodal Decoder integrates question tokens, global video tokens, target visual tokens, and geometric trajectory tokens into a unified language space. The target visual representation combines the initial target-region and trajectory-tube representations:
\begin{equation}
Z_{\mathrm{obj}}
=\mathrm{Concat}(Z_r,Z_{\mathrm{tube}}),
\label{eq:object-representation}
\end{equation}

The multimodal representations are injected into the language model, which autoregressively generates target-related answers:
\begin{equation}
p(y_i\mid y_{<i},V,R_{i,t_0},Q)
=\mathrm{Softmax}(W_o h_i),
\label{eq:answer-generation}
\end{equation}
where $Q$ is the user instruction and $h_i$ denotes the decoder hidden state at step $i$.

By jointly modeling $Z_g$, $Z_{\mathrm{obj}}$, and $Z_{\mathrm{geo}}$, SatMind combines global scene context, target identity, complementary visual--geometric trajectory evidence, enabling target-centric satellite video understanding.

\begin{table*}[!t]
\centering
\begingroup
\small
\setlength{\tabcolsep}{1mm}

\begin{tabular*}{\textwidth}{
@{\extracolsep{\fill}}
l
cc@{\hspace{3pt}}cccc
@{\hspace{5pt}}
cc@{\hspace{3pt}}ccccc
@{\hspace{5pt}}
ccc
@{}
}
\toprule

\multirow{3}{*}{\textbf{Method}}
& \multicolumn{6}{c}{\textbf{Description}}
& \multicolumn{7}{c}{\textbf{Future Motion Prediction}}
& \multicolumn{3}{c}{\textbf{Overall}} \\
\cmidrule(lr){2-7}
\cmidrule(lr){8-14}
\cmidrule(lr){15-17}

& \multicolumn{2}{c}{NLP Metrics}
& \multicolumn{4}{c}{LLM-based Evaluation}
& \multicolumn{2}{c}{NLP Metrics}
& \multicolumn{5}{c}{LLM-based Evaluation}
& \multicolumn{3}{c}{} \\
\cmidrule(lr){2-3}
\cmidrule(lr){4-7}
\cmidrule(lr){8-9}
\cmidrule(lr){10-14}

& MET. & R-L & TC & STD & HD & TE
& MET. & R-L & TC & STD & FMC & HD & TE
& MET. & R-L & TE \\
\midrule

\multicolumn{17}{@{}l}{\emph{Zero-shot General VLMs}} \\

Qwen3-VL-8B
& 40.83 & 17.18 & 27.08 & 27.34 & 23.32 & 25.91
& 33.38 & 14.19 & 24.81 & 17.68 & 22.14 & 23.14 & 21.94
& 37.11 & 15.69 & 23.64 \\

InternVL3.5-8B
& 41.89 & 17.52 & 34.87 & 35.70 & 36.26 & 35.61
& 28.02 & 15.18 & 31.20 & 16.49 & 18.63 & 38.26 & 26.15
& 34.96 & 16.35 & 30.20 \\

GPT-4o
& 40.23 & 17.36 & 31.12 & 28.22 & 28.76 & 29.37
& 30.58 & 15.67 & 31.50 & 14.15 & 18.03 & 30.38 & 23.52
& 35.41 & 16.52 & 26.02 \\

Gemini-3.1-Pro
& 29.23 & 19.93 & 34.90 & 34.17 & 39.77 & 36.28
& 14.64 & 11.97 & 20.78 & 20.05 & 22.44 & 42.69 & 26.49
& 21.94 & 15.95 & 30.69 \\

\midrule
\multicolumn{17}{@{}l}{\emph{Zero-shot General Video-LLMs}} \\

VideoLLaMA2-7B
& 25.40 & 16.80 & 24.00 & 17.00 & 22.00 & 21.00
& 28.70 & 17.40 & 25.00 & 18.00 & 21.00 & 24.00 & 22.00
& 27.05 & 17.10 & 21.57 \\

VideoRefer-7B$^{*}$
& 19.40 & 15.65 & 26.00 & 16.00 & 24.00 & 22.00
& 19.31 & 21.32 & 24.00 & 17.00 & 20.00 & 23.00 & 21.00
& 19.36 & 18.49 & 21.43 \\

\midrule
\multicolumn{17}{@{}l}{\emph{Fine-tuned General Video-LLMs}} \\

Artemis-8B$^{*}$
& 46.02 & 36.60 & 63.41 & 24.60 & 38.86 & 42.29
& 16.65 & 16.92 & 46.77 & 6.20 & 10.20 & 31.68 & 23.71
& 31.34 & 26.76 & 31.67 \\

VideoLLaMA2-7B
& 35.03 & 23.59 & 33.50 & 25.00 & 30.00 & 29.50
& 41.68 & 24.39 & 35.00 & 27.00 & 35.00 & 38.00 & 33.75
& 38.36 & 23.99 & 31.93 \\

\midrule
\multicolumn{17}{@{}l}{\emph{Fine-tuned Remote-Sensing VLMs}} \\

EarthDial-4B
& 56.76 & 32.82 & \textbf{65.66} & 35.30 & 49.42 & 50.13
& 58.09 & 33.80 & \textbf{65.79} & 38.53 & 30.57 & 51.47 & 46.59
& 57.43 & 33.31 & 48.11 \\

RSUniVLM-1B
& 49.95 & 41.17 & 55.24 & 34.71 & 42.84 & 44.26
& 44.17 & 36.29 & 54.62 & 29.48 & 28.39 & 41.76 & 38.56
& 47.06 & 38.73 & 41.01 \\

\midrule
\multicolumn{17}{@{}l}{\emph{Ours}} \\

\textbf{SatMind-8B$^{*}$}
& \textbf{57.37} & \textbf{50.91} & 62.58
& \textbf{41.32} & \textbf{57.21} & \textbf{53.70}
& \textbf{60.69} & \textbf{52.00} & 64.02
& \textbf{41.90} & \textbf{44.62} & \textbf{59.79}
& \textbf{52.58}
& \textbf{59.03} & \textbf{51.46} & \textbf{53.06} \\

\bottomrule
\end{tabular*}
\endgroup

\caption{Results on the two open-ended SatMind-Bench$^{D}$ tasks; $^{*}$ marks target-centric models.}
\label{tab:satmind_d_results}
\end{table*}

\subsection{Progressive Training Strategy}
We propose a three-stage region-to-trajectory strategy that successively
learns generic region understanding, satellite-target identity, and
target-centric temporal reasoning.

\noindent\textbf{Stage 1: Generic region-language alignment.}
Using 50,000 region-description samples from Visual
Genome~\cite{krishna2017visual}, we optimize only TRE while freezing both
visual backbones, TRPTM, and the language model.

\noindent\textbf{Stage 2: Satellite target identity pretraining.}
Using 8,692 single-frame region-classification samples from the SatMind
training set, we further optimize TRE to adapt to small, low-texture, and
visually similar overhead targets.

\noindent\textbf{Stage 3: Trajectory-centered instruction tuning.}
TRPTM propagates the first valid region to produce temporal target
representations and geometric trajectory cues. We jointly update the GSCE
spatiotemporal projector, TRE, and the language model.

\section{Experiments}

\subsection{Implementation Details}
SatMind employs two complementary visual Transformers. A shared
SigLIP-NaViT~\cite{tschannen2025siglip} provides global and regional tokens
for GSCE and TRE, while the frozen MemTrackSeq in
TRPTM~\cite{zhou2025memtrack} uses a candidate-elimination ViT-Base/16
\cite{dosovitskiy2020image} to propagate the target state from the first valid
region. The language decoder is initialized from
Qwen2.5-7B~\cite{wang2024qwen2}.All training stages use AdamW with cosine learning-rate scheduling and BF16
mixed precision. The learning rates are $2\times10^{-4}$,
$1\times10^{-4}$, and $5\times10^{-6}$, respectively. The global branch
samples at most two frames, while the target branch selects four time steps
to construct a $448\times448$ temporal target representation.
\subsection{Results}

\begin{figure*}[!t]
    \centering
    \includegraphics[width=0.98\textwidth]{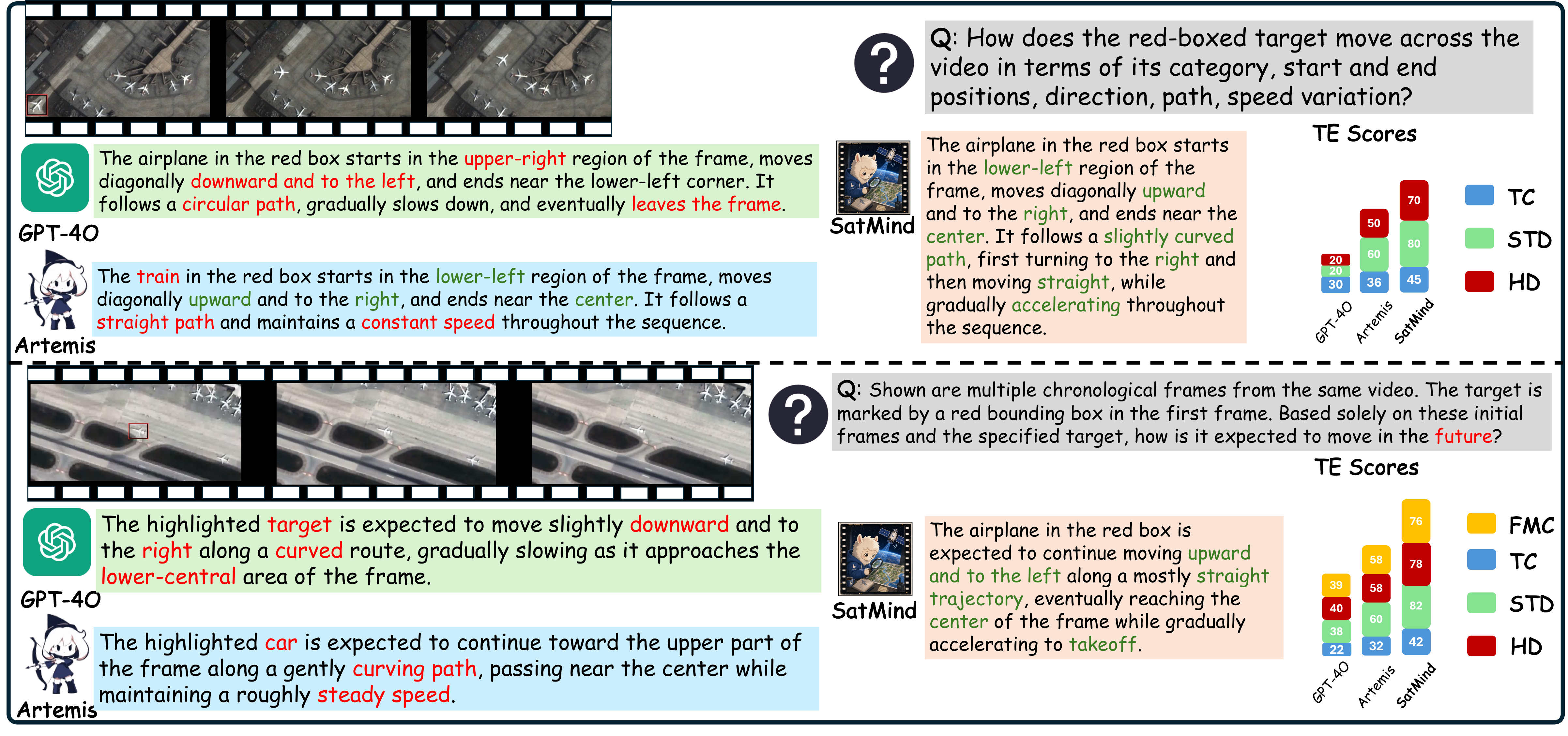}
    \caption{Qualitative comparisons of SatMind, GPT-4o, and Artemis on SatMind-Bench$^{D}$.}
    \label{fig:qualitative_results}
\end{figure*}

SatMind scores 53.70 TE on description and 52.58 on future prediction
(Table~\ref{tab:satmind_d_results}). Its overall TE of 53.06 is 4.95 points
above EarthDial-4B, the strongest baseline, and 22.86 points above zero-shot
InternVL3.5-8B. SatMind also scores 59.03 METEOR and 51.46 ROUGE-L overall.
SatMind also achieves the highest STD
and HD on both tasks and FMC on future prediction, indicating stronger
cross-frame identity preservation and motion understanding.
Figure~\ref{fig:qualitative_results}
shows reduced target and trajectory confusion and motion-consistent outputs.

\begin{table}[!t]
\centering
\begingroup
\fontsize{9pt}{9.5pt}\selectfont
\setlength{\tabcolsep}{2.0pt}
\begin{tabular*}{\columnwidth}{@{\extracolsep{\fill}}lcccc@{}}
\toprule
Methods & S-E & Dir. & Attr. & Overall Acc. \\
\midrule

\multicolumn{5}{l}{\itshape Zero-shot General VLMs} \\

Qwen3-VL-8B
& 58.65 & 24.97 & 46.48 & 43.39 \\

InternVL3.5-8B
& 50.06 & 26.71 & 51.82 & 42.93 \\

GPT-4o
& 60.28 & 22.53 & 45.80 & 42.89 \\

Gemini-3.1-Pro
& 59.23 & 34.82 & 72.61 & 55.68 \\

\midrule
\multicolumn{5}{l}{\itshape Zero-shot General Video-LLMs} \\

VideoLLaMA2-7B
& 28.40 & 24.90 & 27.20 & 26.84 \\

VideoRefer-7B$^{*}$
& 29.73 & 22.88 & 26.53 & 26.38 \\

\midrule
\multicolumn{5}{l}{\itshape Fine-tuned General Video-LLMs} \\

Artemis-8B$^{*}$
& 29.38 & 26.02 & 38.64 & 31.40 \\

VideoLLaMA2-7B
& 36.77 & 32.68 & 38.39 & 35.96 \\

\midrule
\multicolumn{5}{l}{\itshape Fine-tuned Remote-Sensing VLMs} \\

EarthDial-4B
& 81.37 & 33.68 & 88.95 & 68.15 \\

RSUniVLM-1B
& 75.97 & 30.43 & 85.41 & 64.09 \\

\midrule
\multicolumn{5}{l}{\itshape Trajectory-only controls} \\
MemTrackSeq + rules & 67.60 & 42.16 & 35.45 & 48.31 \\
Qwen2.5-VL-7B (tracks) & 72.33 & 45.78 & 62.44 & 60.20 \\
\midrule
\multicolumn{5}{l}{\itshape Ours} \\

\textbf{SatMind-8B$^{*}$}
& \textbf{81.42}
& \textbf{50.87}
& \textbf{91.02}
& \textbf{74.56} \\

\bottomrule
\end{tabular*}
\endgroup
\caption{Multiple-choice accuracy (\%) on SatMind-Bench$^{Q}$.
Overall weights start--end (S-E), direction (Dir.), and trajectory attributes
(Attr.) by 861, 861, and 880 items. $^{*}$ marks target-centric models.}
\label{tab:satmind_q_results}
\end{table}

SatMind answers 1,940 of 2,602 QA items correctly (74.56\%), an estimated
6.41 points ahead of EarthDial-4B (Table~\ref{tab:satmind_q_results}).
Direction remains the hardest task (50.87\%), with nine classes and adjacent
directions as distractors. On attribute QA, the geometric rules score
35.45\% and a fine-tuned Qwen2.5-VL-7B given the same MemTrackSeq tracks
scores 62.44\%. SatMind scores 91.02\%. The rule control tests whether
predicted tracks suffice to recover the labels used to build the answer
choices. Most attribute items pair path shape with displacement variability,
so track jitter can affect either label.

\subsection{Ablation Studies}
The full model reaches 53.06 TE and 74.56\% QA accuracy. Removing TRPTM
causes the largest drops, 7.76 points in TE and 5.92 in QA accuracy.
Removing TRE reduces TE by 4.29 points and QA accuracy by 2.96 points.
Removing temporal-difference selection reduces TE by 2.15 points and QA
accuracy by 0.27 points. Removing STIP reduces them by 2.10 and 1.15 points,
respectively.
\begin{table}[!tb]
    \centering
    \begingroup
    \small
    \setlength{\tabcolsep}{2.5pt}
    \begin{tabular}{cccccc}
        \toprule
        \multicolumn{4}{c}{\textbf{Model Design}} &
        \multicolumn{2}{c}{\textbf{Evaluation}} \\
        \cmidrule(lr){1-4}\cmidrule(lr){5-6}
        \textbf{TRPTM} & \textbf{TRE} & \textbf{TD Sel.} &
        \textbf{STIP} & \textbf{TE} & \textbf{Acc.} \\
        \midrule
        $\times$     & $\checkmark$ & $\checkmark$ & $\checkmark$ & 45.30 & 68.64 \\
        $\checkmark$ & $\times$     & $\checkmark$ & $\checkmark$ & 48.77 & 71.60 \\
        $\checkmark$ & $\checkmark$ & $\times$     & $\checkmark$ & 50.91 & 74.29 \\
        $\checkmark$ & $\checkmark$ & $\checkmark$ & $\times$     & 50.96 & 73.41 \\
        $\checkmark$ & $\checkmark$ & $\checkmark$ & $\checkmark$ &
        \textbf{53.06} & \textbf{74.56} \\
        \bottomrule
    \end{tabular}
    \endgroup
    \caption{Ablation study of SatMind components.}
    \label{tab:satmind_ablations}
\end{table}

\begin{table}[!tb]
    \centering
    \begingroup
    \small
    \setlength{\tabcolsep}{3pt}

    \makebox[\linewidth][c]{%
        \begin{tabular}{
            @{\hspace{5pt}}
            lc
            @{\hspace{15pt}}c
            @{\hspace{15pt}}c
            @{\hspace{5pt}}
        }
            \toprule
            \textbf{Parameter} & \textbf{Value} &
            \textbf{TE} & \textbf{Acc.} \\
            \midrule

            \multirow{3}{*}{\textbf{TRPTM} ($K$)}
            & 2 & 52.20 & 74.33 \\
            & 4 & \textbf{53.06} & \textbf{74.56} \\
            & 8 & 51.50 & 72.89 \\
            \midrule

            \multirow{3}{*}{\textbf{TRE} ($M$)}
            & 5  & 50.80 & 71.64 \\
            & 10 & \textbf{53.06} & \textbf{74.56} \\
            & 20 & 51.60 & 71.75 \\
            \midrule

            \multirow{3}{*}{\textbf{GSCE} ($\rho$)}
            & 0.25 & \textbf{53.06} & \textbf{74.56} \\
            & 0.50 & 52.50 & 73.79 \\
            & 0.75 & 52.80 & 74.37 \\
            \bottomrule
        \end{tabular}%
    }

    \endgroup
    \caption{
        Parameter sensitivity of SatMind, where $K$ denotes the number
        of target time steps in TRPTM, $M$ denotes the number of region
        prototypes in TRE, and $\rho$ denotes the token retention ratio
        in GSCE.
    }
    \label{tab:satmind_parameter_sensitivity}
\end{table}

\subsection{Parameter Sensitivity}
We varied $K$, $M$, and $\rho$ one at a time on the 43-video test split
(Table~\ref{tab:satmind_parameter_sensitivity}). We selected $K=4$, $M=10$,
and $\rho=0.25$ based on the scores from this split.

\section{Conclusion}
We introduce target-centric satellite video understanding and SatMind-Bench,
the first benchmark for this problem comprising five complementary tasks. We
further propose the SatMind Baseline, which jointly leverages identity
prototypes, region propagation, trajectory tubes, and geometric cues to
maintain cross-frame target consistency and mitigate target and trajectory
confusion under densely distributed objects and complex motion patterns. It reaches 53.06 TE and 74.56\% QA accuracy overall.
Nevertheless, the current benchmark remains limited in target categories,
video duration, and imaging conditions. Fine-grained direction estimation
remains inaccurate under subtle displacement, severe occlusion, abrupt scale
variation, and neighboring directions, while long-term motion prediction is
still uncertain. Future work will expand data and sensor diversity, include
more complex motion patterns, and strengthen directional reasoning, identity
preservation, and cross-domain generalization under challenging observation
conditions across diverse real-world satellite scenarios.

\bibliography{ref}

\end{document}